\documentclass[letterpaper, 10 pt, conference]{ieeeconf}

\IEEEoverridecommandlockouts                            
\usepackage{amsmath}
\usepackage{cite}   
\usepackage{graphicx}   
\usepackage{placeins}   
\usepackage{stfloats} 
\usepackage{booktabs}
\usepackage{graphicx}
\usepackage{xcolor}
\usepackage{soul}
\newcommand{\mycomment}[1]{}

\title{\LARGE \bf
Towards the Design and Modeling of a Portable Robotically Steerable Guidewire
}

\author{Ismail A. Auta, Harith S. Gallage, Nazia H. Dana, and Ronghuai Qi, \IEEEmembership{Member, IEEE} %
\thanks{This work was supported in part by the Faculty Top Tier Doctoral Graduate Research Assistantship (TTDGRA) Award and the Faculty Opportunity Award (FOA) from the University of Nevada, Las Vegas. \emph{(Corresponding author: Ronghuai Qi.)}}
\thanks{The authors are with the Robotics and Healthcare Systems (RoboHS) Laboratory, Department of Mechanical Engineering, University of Nevada, Las Vegas (UNLV), Las Vegas, NV, USA (e-mail: auta@unlv.nevada.edu; gallage@unlv.nevada.edu; danan3@unlv.nevada.edu; ronghuai.qi@unlv.edu).}
}

\begin{document}

\maketitle
\thispagestyle{empty}
\pagestyle{empty}

\begin{abstract}
Robotically steerable guidewires offer improved navigation capabilities for minimally invasive endovascular interventions, but compact actuation and accurate tip-position prediction remain challenging.
This paper presents the design, modeling, and experimental evaluation of a portable four-degree-of-freedom (4-DOF) robotically steerable guidewire system.
The system integrates a compact actuation mechanism (35~mm in diameter and 115.5~mm in length) with a surgical instrument holding arm.
Five DC motors provide guidewire linear translation, axial rotation, tendon-driven bending, and inner-tube translation, incorporating a dual-motor spur-gear mechanism for axial rotation.
A forward kinematic model is developed considering asymmetric notch geometry, tendon elasticity, friction, and variable effective bending length.
Experimental validation against electromagnetic tracking measurements yielded 3D tip-position root-mean-square errors (RMSEs) of 0.12, 0.78, and 1.44~mm for linear translation, tendon bending, and combined actuation, respectively.
Bending experiments reveal repeatable loading--unloading hysteresis and a 36.94\% reduction in peak lateral tip deflection with 20~mm inner-tube insertion.
These findings demonstrate the feasibility of the proposed compact actuation system and provide an experimentally evaluated kinematic framework for robotic guidewire control.
\end{abstract}

\section{Introduction}

Cardiovascular diseases (CVDs) are among the most significant global health challenges, accounting for approximately 19.2 million deaths worldwide in 2023 \cite{GBDCVD2025}. Minimally invasive endovascular interventions are used to treat cardiovascular diseases, reducing surgical trauma and recovery time compared with open surgery \cite{Sun2025Review}. Guidewires play an essential role in these procedures by navigating the vasculature and providing a pathway for catheters, balloons, stents, and other therapeutic devices \cite{Jeong2020COAST,Brumfiel2025Stiffness}.

Conventional guidewires are typically flexible instruments made from stainless steel or nitinol, with different stiffnesses and tip configurations suited to specific vascular conditions \cite{Lis2022Advancement,Jeong2020COAST}. 
Navigating tortuous, sharply angled, or calcified vessels can be challenging and may require experienced operators and multiple guidewires \cite{Jeong2020COAST,Brumfiel2025Stiffness}. Additionally, conventional fluoroscopic guidance provides limited depth information and exposes patients and medical personnel to ionizing radiation \cite{Sarma2022Kinematics,Sun2025Review}.

\begin{figure}[t]
\centering
\includegraphics[width=0.8\linewidth]{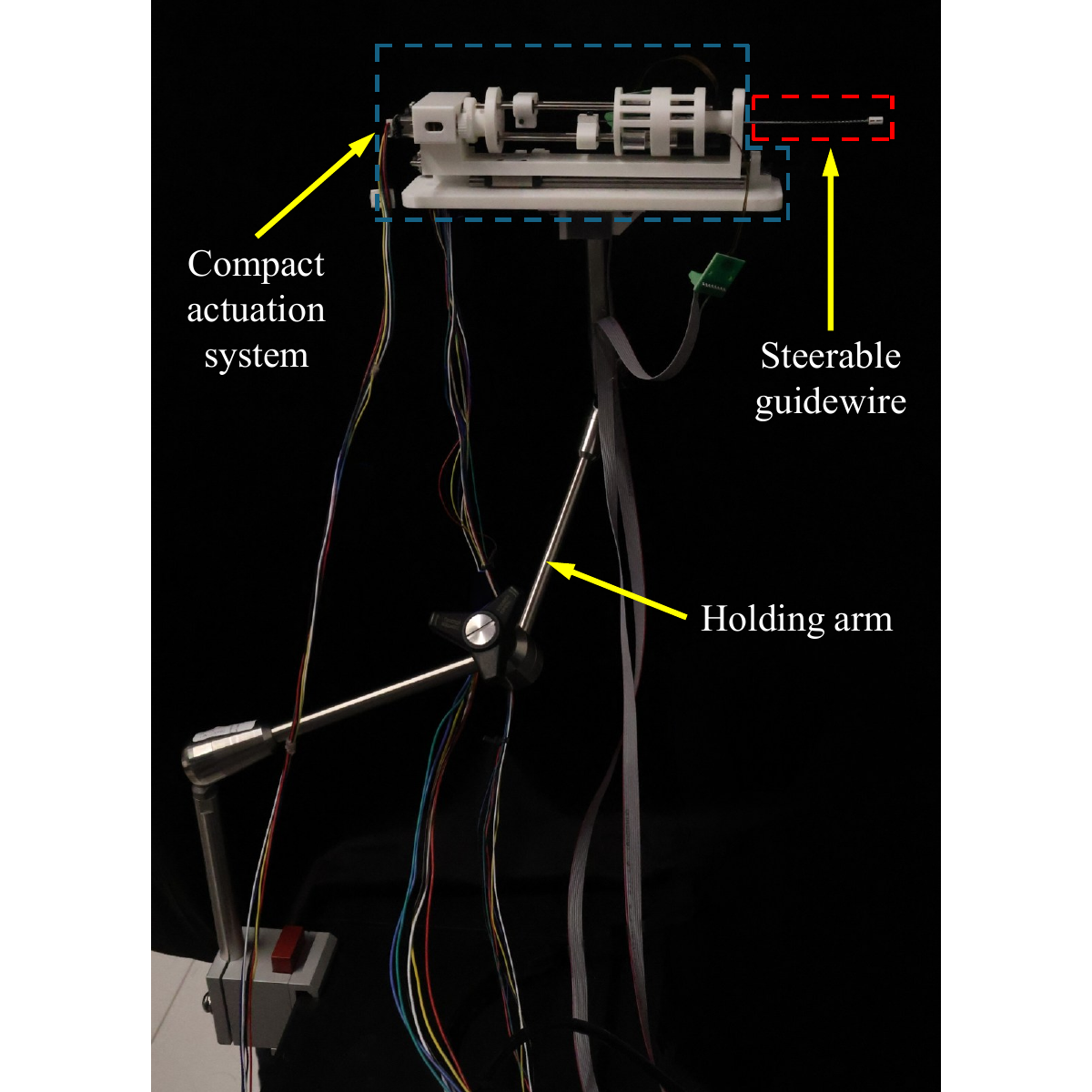}
 \vspace{-0.2cm}
\caption{Overview of the proposed portable robotic guidewire system, showing the surgical instrument holding arm, compact actuation system, and steerable guidewire.}
\label{fig:fig1}
\vspace{-0.6cm}
\end{figure}

To address these limitations, robotically steerable guidewires have been investigated using magnetic actuation, tendon-driven mechanisms, and concentric-tube configurations \cite{Jeong2020COAST,Sun2025Review}. Magnetic systems use externally applied magnetic fields for steering, while tendon-driven mechanisms generate controlled bending through tendon tension \cite{Jeong2020COAST,Lis2022Advancement}. Concentric-tube designs use relative tube motion to modify the bending configuration \cite{Chitalia2023LargeDeflection, Jeong2020COAST}. Combining tendon-driven actuation with concentric tubes enables independent control of bending curvature and bending length, improving navigation through curved vascular pathways \cite{Jeong2020COAST}.

Several studies have explored tendon-driven continuum mechanisms for minimally invasive applications. York et al. \cite{York2015Wrist} developed a miniature tendon-driven wrist using an asymmetrically notched nitinol tube and reported differences between predicted and experimental bending behavior, suggesting that tendon elongation was a major contributing factor. Jeong et al. \cite{Jeong2020COAST} introduced the COaxially Aligned STeerable (COAST) guidewire, enabling independent control of bending curvature and length for follow-the-leader navigation. However, free-space experiments showed larger positioning errors at higher curvatures, which the authors mainly attributed to mechanical coupling between tube segments. Lis et al. \cite{Lis2022Advancement} developed a compact advancement mechanism for the COAST guidewire and demonstrated navigation through ex vivo porcine vasculature. Sarma et al. \cite{Sarma2022Kinematics} developed forward kinematics and Jacobian-based control for three-dimensional COAST navigation, reporting positioning deviations associated with mechanical coupling, backlash, and interference from the electromagnetic tracking sensor.

\begin{figure}[t]
\centering
\includegraphics[width=0.9\linewidth]{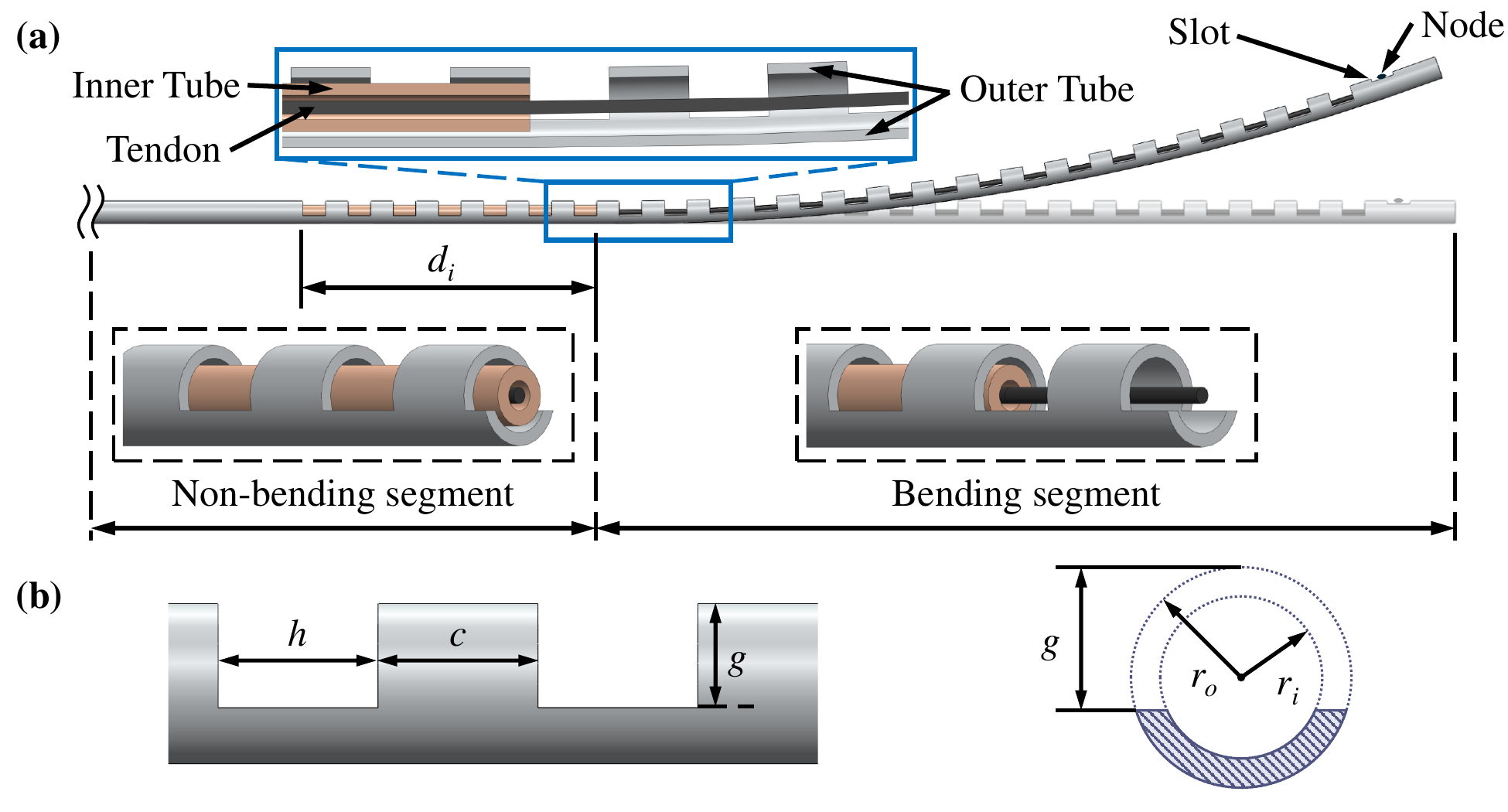}
\vspace{-0.2cm}
 \caption{(a) Internal structure of the guidewire with outer and inner tubes, and a single nitinol tendon, and (b)
illustration of notch parameters on the micromachined outer tube.}
\label{fig:guidewire}
\end{figure}

\begin{table}[t]
\centering
\caption{Specifications of the Steerable Guidewire}
\label{tab:guidewire2}
\footnotesize
\setlength{\tabcolsep}{4pt}
\renewcommand{\arraystretch}{1.05}
\begin{tabular}{@{}lccc@{}}
\toprule
\textbf{Parameter} & \textbf{Outer tube} & \textbf{Inner tube} & \textbf{Tendon} \\
\midrule
Material                & Nitinol & Nitinol & Nitinol \\
Length (mm)             & 104     & 171   & $\approx 179$ \\
Outer diameter (mm)     & 0.998    & 0.660   & 0.160 \\
Inner diameter (mm)     & 0.739    & 0.406  & --    \\
Notch depth, $g$ (mm)   & 0.65    & --      & --    \\
Notch length, $h$ (mm)  & 1.00    & --      & --    \\
Notch spacing, $c$ (mm) & 1.00    & --      & --    \\
Number of notches, $N$  & 24      & --      & --    \\
\bottomrule
\end{tabular}
\vspace{-0.2cm}
\end{table}

Further research has addressed guidewire mechanics, sensing, and safety. Chitalia et al. \cite{Chitalia2023LargeDeflection} investigated large-deflection behavior, machining-induced pre-curvature, friction, and hysteresis in the COAST guidewire. Brumfiel et al. \cite{Brumfiel2024Force} developed an image-based method for estimating external contact forces, while Ravigopal et al. \cite{Ravigopal2024Rotation} introduced independent middle-tube rotation for three-dimensional steering. More recently, Brumfiel et al. \cite{Brumfiel2025Stiffness} developed a variable-stiffness steerable guidewire, and Barr\'{e} and Desai \cite{Barre2025Balloon} investigated a tendon-driven guidewire with a retractable distal balloon to improve tissue interaction.

Despite these advancements, accurate distal tip positioning and reliable navigation remain challenging. Mechanical coupling, tendon friction, elastic deformation, backlash,
and hysteresis can introduce discrepancies between actuator displacement, predicted guidewire configuration, and actual tip motion \cite{Sarma2022Kinematics,Chitalia2023LargeDeflection}. Furthermore, limited distal sensing and incomplete three-dimensional information from fluoroscopic imaging complicate navigation and the assessment of vessel-wall interactions \cite{Sun2025Review,Brumfiel2024Force}. Addressing these challenges requires reliable actuation and accurate kinematic modeling for predicting guidewire configuration \cite{Jones2006Kinematics,Webster2010Review}.

This paper presents the design, modeling, and experimental evaluation of a portable robotically steerable guidewire system. As illustrated in Fig.~\ref{fig:fig1}, the proposed system integrates a compact actuation mechanism with a surgical instrument holding arm and provides four controllable motions: guidewire translation, axial rotation, tendon-driven bending, and inner-tube translation. The main contributions of this work are: \begin{enumerate}
    \item The design and implementation of a portable compact 4-DOF actuation mechanism compatible with a commercial surgical instrument holding arm.

    \item The implementation of a dual-motor axial rotation mechanism designed to minimize torsional joint backlash through a shared spur-gear transmission.
   
    \item The development and experimental evaluation of a forward kinematic model incorporating asymmetric notch geometry, tendon elasticity, friction, and variable effective bending length.

\end{enumerate}

\section{Robotic Guidewire  }

\begin{figure}[t]
\centering
\includegraphics[width=0.9\linewidth]{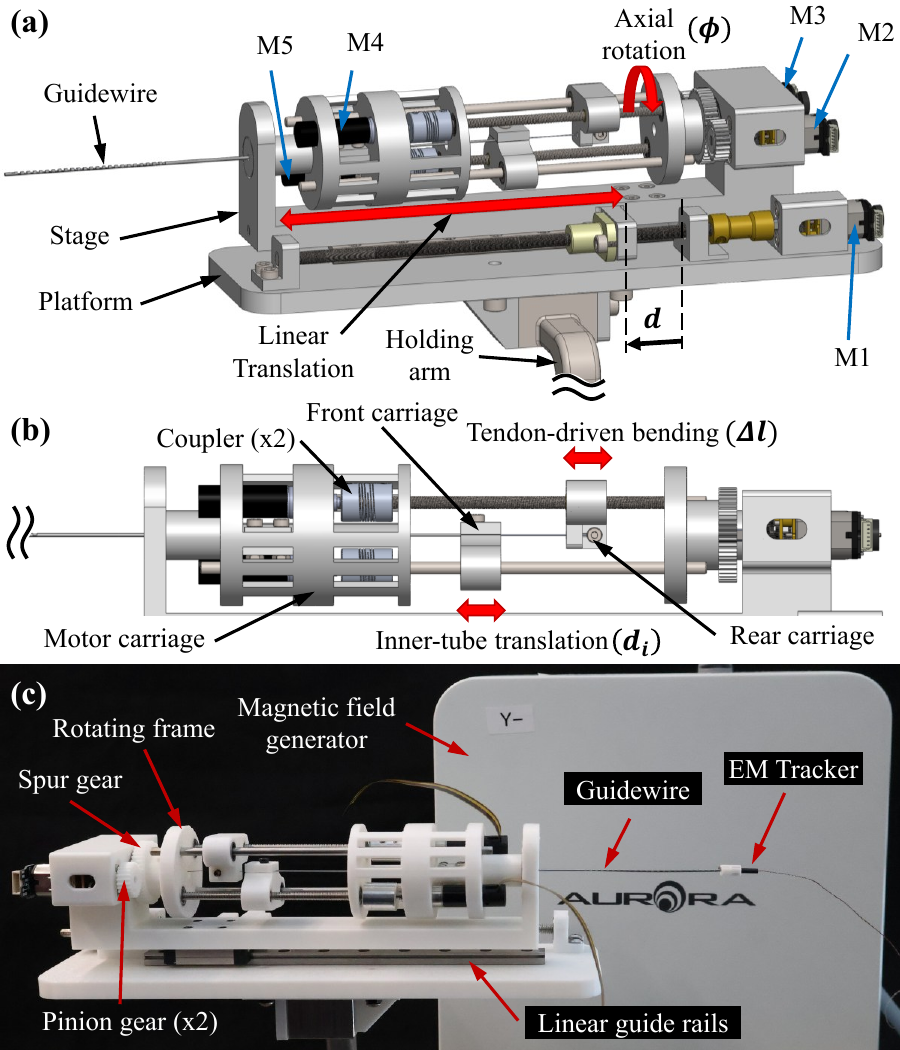}

\caption{(a) Schematic of the compact actuation mechanism, (b) internal mechanism of the moving stage, and (c) experimental setup with the developed actuation mechanism.}
\label{fig:actuation}
\vspace{-0.4cm}
\end{figure}

This section introduces the mechanical design of the tendon-driven steerable guidewire robot and describes the compact actuation mechanism that controls its four actuated motions. The actuation system is mounted on a surgical instrument holding arm, which allows it to be positioned relative to the patient.

\subsection{Steerable Guidewire Design}
The guidewire consists of two coaxial Nitinol tubes and a single tendon (Fig.~\ref{fig:guidewire}(a)). The outer tube has $N = 24$ identical asymmetric notches, machined with a Pocket NC V2-10 CNC mill (Penta Machine Co., USA), which allow unidirectional bending toward the notched side. An unnotched inner tube slides inside the outer tube. The tendon runs through the inner tube and is anchored in a slot at the distal end of the outer tube with a node. Therefore, pulling it closes the notches and bends the guidewire.

The guidewire has a bending segment, where only the outer tube and the tendon are present. In the non-bending segment, the inner tube overlaps and stiffens the outer tube. The position of the inner-tube tip sets the effective bending length, and the tendon displacement sets the bending angle. Together with axial rotation and translation of the whole guidewire, the robot is described by
\begin{equation}
\mathbf{q} =
\begin{bmatrix}
\phi & \Delta l & d_i & d
\end{bmatrix}^{T},
\label{eq:q}
\end{equation}
where $\phi$ is the axial rotation angle, $\Delta l$ is the tendon displacement, $d_i$ is the inner-tube displacement starting from the first notch of the outer tube, and $d$ is the translation of the guidewire platform. The notches, with depth $g$, length $h$, and spacing $c$ (Fig.~\ref{fig:guidewire}(b)), span 47~mm of the outer tube; Table~\ref{tab:guidewire2} lists the guidewire specifications.

\subsection{Compact Actuation Mechanism}

 The compact actuation mechanism uses five DC motors (M1--M5) to control the four variables in Eq.~\eqref{eq:q}. It consists of a rotating cylindrical frame, 35~mm in diameter and 115.5~mm long between its end plates, mounted on a translating stage. The outer tube is fixed to the front of the frame, so it rotates and translates with the frame.


\begin{figure}[t]
\centering
\includegraphics[width=0.8\linewidth]{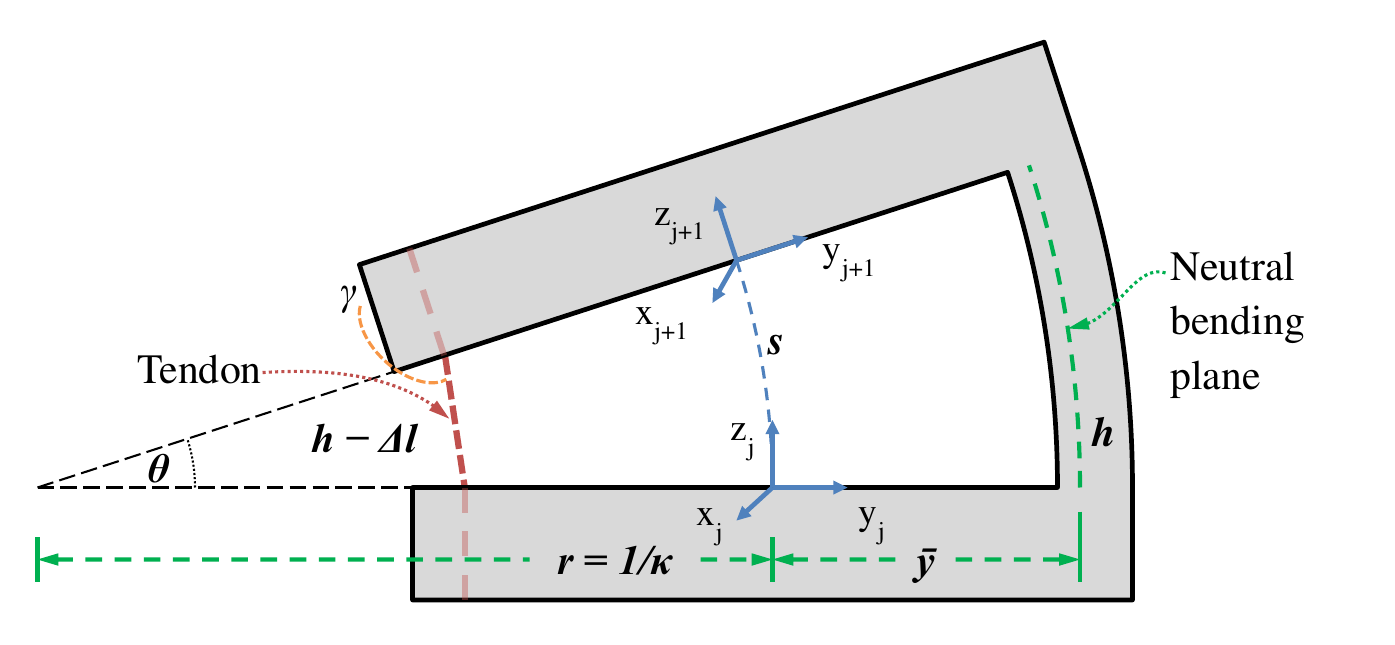}
\caption{Geometric parameters and coordinate frames of a single asymmetric notch.}
\label{fig:actuationIkinematic}
\vspace{-0.4cm}
\end{figure}

Guidewire translation is produced by moving the stage. Motor M1, a 380:1 DC gearmotor (Pololu Corp., NV, USA), drives the stage through an M4$\times$0.7 lead screw, while a linear rail on the base plate guides its motion. Axial rotation is actuated by two additional 380:1 DC gearmotors (M2 and M3), each driving a pinion that meshes with a common spur gear attached to the rotating frame. The dual-motor configuration is designed to minimize torsional joint backlash in the axial rotation transmission. Each motor is controlled independently using an encoder-based PID controller.

The tendon and the inner tube are actuated by two miniature brushed DC motors, labeled M4 and M5 (RE 8 motor with GP~8 gearhead, Maxon Precision Motors, MA, USA), which are mounted in the motor carriage. Each motor drives an M3~$\times$~0.5 lead screw through a flexible coupling, and each lead screw moves a carriage along a guide rod. The inner tube is clamped to the front carriage, driven by M5, and the tendon passes through the inner tube to the rear carriage, driven by M4. Because the motor carriage rotates and translates with the frame, changes in $\phi$ and $d$ do not alter $\Delta l$ or $d_i$.

\section{KINEMATIC AND STATIC MODELING}
\label{sec:kinematic_static_modeling}

\subsection{Notch Geometry and Neutral Bending Plane}

The steerable guidewire contains a series of identical asymmetric notches that facilitate bending toward the cutout side under tendon actuation. The cross-sectional geometry of a single notch is illustrated in Fig.~\ref{fig:actuationIkinematic}. Following the approach presented in \cite{York2015Wrist}, the asymmetric removal of material shifts the neutral axis from the geometric center of the original tube. The neutral-axis offset is determined from the areas and centroids of the remaining outer and inner circular segments as
\begin{equation}
\bar y=\frac{\bar y_o A_o-\bar y_i A_i}{A_o-A_i},
\label{eq:neutral_axis}
\end{equation}
where $A_o$ and $A_i$ are the areas of the outer and inner circular segments, respectively, and $\bar y_o$ and $\bar y_i$ are their corresponding centroidal distances.

\begin{equation}
\begin{alignedat}{2}
\bar{y}_o &= \frac{4r_o\sin^3(\varphi_o/2)}
{3(\varphi_o-\sin\varphi_o)}, \quad
&\bar{y}_i &= \frac{4r_i\sin^3(\varphi_i/2)}
{3(\varphi_i-\sin\varphi_i)}, \\[6pt]
A_o &= \frac{r_o^2}{2}(\varphi_o-\sin\varphi_o),
&
A_i &= \frac{r_i^2}{2}(\varphi_i-\sin\varphi_i), \\[6pt]
\varphi_o &= 2\cos^{-1}\left(\frac{g-r_o}{r_o}\right),
&
\varphi_i &= 2\cos^{-1}\left(\frac{g-r_o}{r_i}\right).
\end{alignedat}
\end{equation}
Here, $r_o$ and $r_i$ denote the outer and inner radii of the guidewire tube, respectively, $g$ is the notch depth, and $\varphi_o$ and $\varphi_i$ are the corresponding circular-segment angles. These expressions apply to notch depths at least equal to the outer radius, with the cutting plane intersecting both the outer and inner circular boundaries.

The bending stiffness of the notched section depends on the second moment of area of the remaining cross-section about its neutral axis \cite{Chitalia2023LargeDeflection, York2015Wrist}. Applying the parallel-axis theorem gives
\begin{equation}
I=I_{xx}-A\bar y^2,\qquad I_{xx}=I_o-I_i,\qquad A=A_o-A_i.
\label{eq:neutral_inertia}
\end{equation}

The second moments $I_o$ and $I_i$ of the outer and inner circular segments about the original cross-sectional reference axis are obtained from

\begin{equation}
I_j=\frac{r_j^4}{4}\left[\sin^{-1}\!\left(\frac{a}{r_j}\right)+\frac{\pi}{2}\right]-\frac{a\sqrt{r_j^2-a^2}\,(r_j^2-2a^2)}{4},
\label{eq:section_properties}
\end{equation}

where $a=r_o-g$ is the signed position of the notch cutting plane relative to the tube center and $j\in\{o,i\}$. This formulation accounts for the asymmetric material removal when evaluating the bending stiffness used in the tendon-driven model.

For $N$ identical notches of height $h$ and spacing $c$, the total length of the notched section is
\begin{equation}
L_b=Nh+(N-1)c.
\label{eq:bending_length}
\end{equation}

The inner tube is translated along the guidewire axis to modify the exposed bending section. Assuming the region supported by the inner tube remains straight, the effective bending length is approximated as
\begin{equation}
L_{\mathrm{eff}}=L_b-\max(0,\min(d_i,L_b)),
\label{eq:effective_length}
\end{equation}
where $d_i$ denotes the inner-tube insertion measured from the proximal end of the notched section.

\begin{figure*}[!t]
\centering
\includegraphics[width=0.8\linewidth] {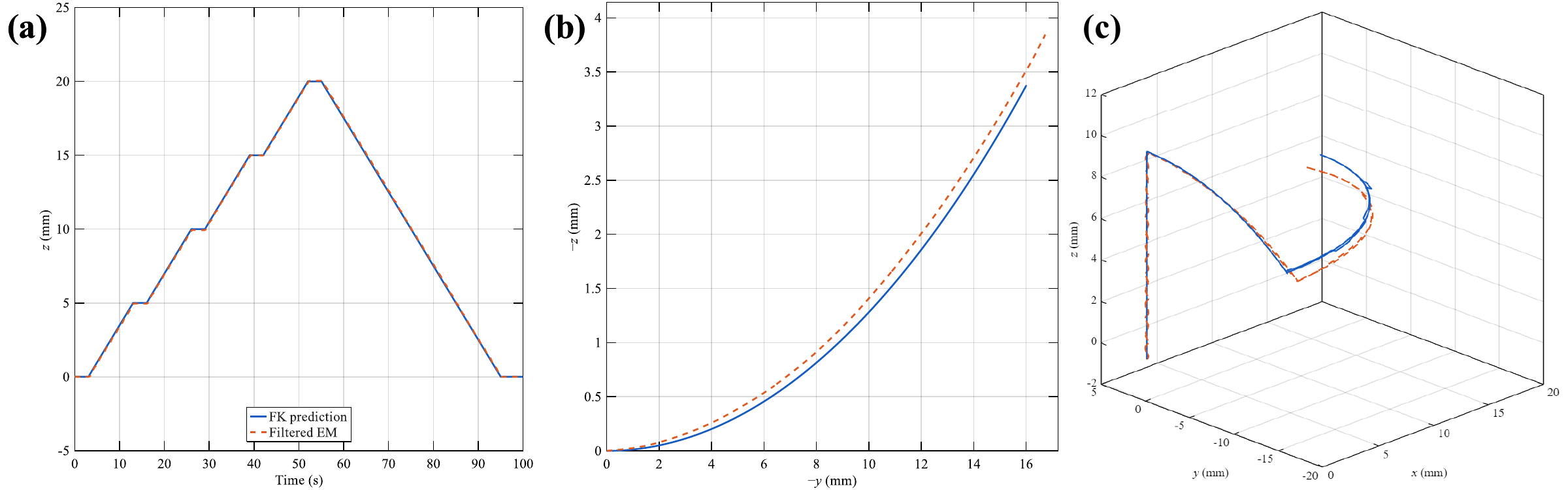}
\caption{Comparison of forward kinematic predictions and electromagnetic tracking measurements under three actuation conditions: (a) guidewire linear translation, (b) tendon-actuated bending during loading, and (c) combined linear translation, axial rotation, and tendon actuation.}
\label{fig:fk_em_comparison}

\end{figure*}

\subsection{Tendon Displacement--Curvature Model}

The tendon-driven bending behavior is modeled by combining geometric tendon shortening, elastic elongation, and an empirical friction factor, building on the modeling approaches presented in \cite{Sarma2022Kinematics, York2015Wrist, Chitalia2023LargeDeflection}. The effective tendon moment arm is $\Delta y_t=r_i+\bar y$, while the notch-spacing correction factor is $\beta=h/(h+c)$ \cite{Jeong2020COAST}.

Assuming quasi-static bending, the tendon tension required to generate curvature $\kappa$ is
\begin{equation}
F_t=\frac{EI\kappa}{\beta\Delta y_t},
\label{eq:tendon_force}
\end{equation}
where $E$ is the Young's modulus of the outer tube and $I$ is the second moment of area about the neutral axis.

The total tendon displacement consists of geometric shortening and elastic elongation. The geometric component is approximated by $\Delta L_{\mathrm{kin}}\approx\Delta y_tL_{\mathrm{eff}}\kappa$, while the elastic tendon elongation is $F_tL_{\mathrm{total}}/(E_t\pi r_t^2)$, where $E_t$, $r_t$, and $L_{\mathrm{total}}$ denote the tendon Young's modulus, radius, and total length, respectively.

To account for tendon friction, an empirical amplification factor $F_f=\eta^{N_f}$ is introduced, where $\eta=1.015$ is approximated experimentally and $N_f=NL_{\mathrm{eff}}/L_b$ represents the effective number of exposed notches. The resulting tendon displacement model is

\begin{equation}
\Delta l=\Delta y_t\,L_{\mathrm{eff}}\,\kappa+F_f\,\frac{EI\,L_{\mathrm{total}}}{\beta\,\Delta y_t\,E_t\,\pi r_t^2}\,\kappa.
\label{eq:tendon_displacement}
\end{equation}

Rearranging yields the curvature as a function of the tendon displacement:
\begin{equation}
\kappa=\frac{\Delta l}{\Delta y_tL_{\mathrm{eff}}+F_f\displaystyle\frac{EI L_{\mathrm{total}}}{\beta\Delta y_tE_t\pi r_t^2}}.
\label{eq:curvature}
\end{equation}

\subsection{Guidewire Tip Position Model}

The exposed bending section is approximated as a constant-curvature segment with bending angle $\theta=\kappa L_{\mathrm{eff}}$ \cite{York2015Wrist}. The local $z$-axis is aligned with the straight guidewire, and positive tendon displacement produces bending toward the negative $y$-direction. The homogeneous transformation of the bending section is
\begin{equation}
\mathbf T_{\mathrm{CC}}=
\begin{bmatrix}
1&0&0&0\\
0&\cos\theta&-\sin\theta&\frac{\cos\theta-1}{\kappa}\\
0&\sin\theta&\cos\theta&\frac{\sin\theta}{\kappa}\\
0&0&0&1
\end{bmatrix}.
\label{eq:cc_transform}
\end{equation}

The complete forward kinematic transformation includes prismatic insertion $d$, axial rotation $\phi$, inner-tube insertion $d_i$, and the distal straight-section length $b=5.5$ mm:

\begin{equation}
\mathbf{T}_{\mathrm{FK}} = \mathbf{T}_z(d)\,\mathbf{R}_z(\phi)\,\mathbf{T}_z(d_i)\,\mathbf{T}_{\mathrm{CC}}\,\mathbf{T}_z(b).
\label{eq:fk_transform}
\end{equation}

Here, $\mathbf T_z(\cdot)$ denotes translation along the $z$-axis, and $\mathbf R_z(\phi)$ denotes axial rotation about the $z$-axis.

The bending-section endpoint is given by $y_b=(\cos\theta-1)/\kappa$ and $z_b=\sin\theta/\kappa$. Including the distal straight section gives $y_{\mathrm{tip}}=y_b-b\sin\theta$ and $z_{\mathrm{tip}}=d_i+z_b+b\cos\theta$.

The resulting guidewire tip position is
\begin{equation}
\begin{aligned}
x_t&=-\sin\phi\,(y_b-b\sin\theta),\\
y_t&=\cos\phi\,(y_b-b\sin\theta),\\
z_t&=d+d_i+z_b+b\cos\theta.
\end{aligned}
\label{eq:tip_position}
\end{equation}

For the straight configuration, $\kappa\rightarrow0$, the bending-section position approaches $y_b=0$ and $z_b=L_{\mathrm{eff}}$.


\section{Experimental Results and Discussion}
\label{sec:results_discussion}

The proposed robotic system was experimentally evaluated to assess its actuation performance, forward kinematic prediction accuracy, and guidewire bending characteristics. First, encoder-based position-tracking experiments were conducted to evaluate the performance of the five-motor actuation system. Next, the forward kinematic model was validated by comparing the predicted guidewire tip positions with measurements obtained using a 6-DOF electromagnetic (EM) tracking system (Aurora, Northern Digital Inc., Canada) under individual and combined actuation conditions. Finally, the guidewire bending behavior was characterized by examining tip deflection under tendon actuation, loading--unloading hysteresis, and the influence of inner-tube insertion on bending deformation.

\subsection{Actuation System Performance}
\label{subsec:actuation_performance}

The position-tracking performance of the five actuators was evaluated under closed-loop control using encoder feedback. Each actuator was tested individually by comparing its measured position with the commanded reference trajectory. The experiments covered guidewire insertion and inner-tube translation ranges of 0--20~mm, axial rotation of 0--90$^\circ$, and tendon displacement of 0--0.9~mm. Each experiment was repeated three times, and the RMSE and standard deviation were calculated from the individual trials.

As summarized in Table~\ref{tab:actuation_results}, the three linear actuators achieved mean RMSE values below 0.014~mm, while the two axial rotation actuators achieved mean RMSE values of 0.16$^\circ$ and 0.08$^\circ$, respectively. These results demonstrate consistent encoder-based position tracking across the tested actuation ranges.

\begin{table}[t]
\centering
\caption{Experimental Actuator Tracking Performance}
\label{tab:actuation_results}
\footnotesize
\setlength{\tabcolsep}{4pt}
\begin{tabular}{lcc}
\toprule
Actuator & Range & RMSE (Mean $\pm$ SD) \\
\midrule
Guidewire insertion
& 0--20 mm & $0.0131 \pm 0.0006$ mm \\
Axial rotation 1
& 0--90$^\circ$ & $0.1599 \pm 0.0191^\circ$ \\
Axial rotation 2
& 0--90$^\circ$ & $0.0804 \pm 0.0047^\circ$ \\
Tendon displacement
& 0--0.9 mm & $0.0037 \pm 0.0004$ mm \\
Inner-tube translation
& 0--20 mm & $0.0128 \pm 0.0002$ mm \\
\bottomrule
\end{tabular}
\vspace{-0.2cm}
\end{table}

\subsection{Forward Kinematics Validation}

The proposed forward kinematic (FK) model was experimentally validated by comparing the predicted guidewire tip positions with measurements obtained from the EM tracking system. Three experimental conditions were investigated, with each experiment repeated three times. First, guidewire linear translation was evaluated over a displacement range of 0--20~mm through insertion and retraction. Second, tendon-actuated bending was examined while maintaining fixed guidewire insertion and axial rotation. Finally, combined linear translation, axial rotation, and tendon actuation were performed to evaluate the model under three-dimensional motion. The inner tube remained fully retracted from the notched bending section throughout the experiments.

The EM measurements were filtered to reduce measurement noise before comparison with the FK predictions. Fig. ~\ref{fig:fk_em_comparison} presents the predicted and measured guidewire trajectories under the three experimental conditions. Fig. ~\ref{fig:fk_em_comparison}(a) shows the axial displacement during linear translation. Fig. ~\ref{fig:fk_em_comparison}(b) illustrates the lateral deflection and axial shortening during tendon-actuated bending. Fig. ~\ref{fig:fk_em_comparison}(c) presents the three-dimensional tip trajectory during combined actuation.

The tip-position prediction error was evaluated using the Euclidean distance between the predicted and measured positions. The RMSE was calculated independently for each trial, and the mean and standard deviation were determined across the three trials for each experimental condition. The maximum position error was obtained from the largest instantaneous error recorded across the three trials.

The quantitative results are summarized in Table~\ref{tab:fk_validation_metrics}. The lowest prediction error was obtained during linear translation, while larger errors were observed during tendon-actuated bending and combined actuation.  Differences between the predicted and measured positions may arise from elastic deformation, nonuniform bending of the notched section, and limitations of the constant-curvature approximation. Coordinate-frame alignment and electromagnetic measurement disturbances may also contribute to the observed discrepancies.

\begin{table}[t]
    \centering
    \caption{Forward Kinematics Validation Results}
    \label{tab:fk_validation_metrics}
    \footnotesize
    \setlength{\tabcolsep}{4pt}
    \begin{tabular}{lcc}
        \toprule
        Experimental Condition & 3D RMSE (mm) & Max. Error (mm) \\
        \midrule
        B1: Linear translation & $0.12 \pm 0.02$ & 0.22 \\
        B2: Tendon bending & $0.78 \pm 0.06$ & 2.03 \\
        B3: Combined actuation & $1.44 \pm 0.04$ & 3.15 \\
        \bottomrule
    \end{tabular}
\end{table}

\subsection{Guidewire Bending Performance}
\label{subsec:bending_performance}

The bending characteristics of the steerable guidewire were investigated by evaluating tendon loading--unloading hysteresis and the influence of inner-tube insertion on lateral tip deflection.

The loading--unloading hysteresis of the guidewire was evaluated using a triangular tendon displacement trajectory ranging from 0 to 0.9~mm, with loading and unloading durations of 20~s each. Three experimental trials were conducted while maintaining fixed guidewire insertion and axial rotation, with the inner tube retracted from the bending section. The lateral tip deflection was obtained from the EM measurements relative to the initial tip position. The measured tendon displacement from the motor encoder was used to characterize the bending response.

\begin{figure}[t]
    \centering
    \includegraphics[width=0.8\columnwidth]
    {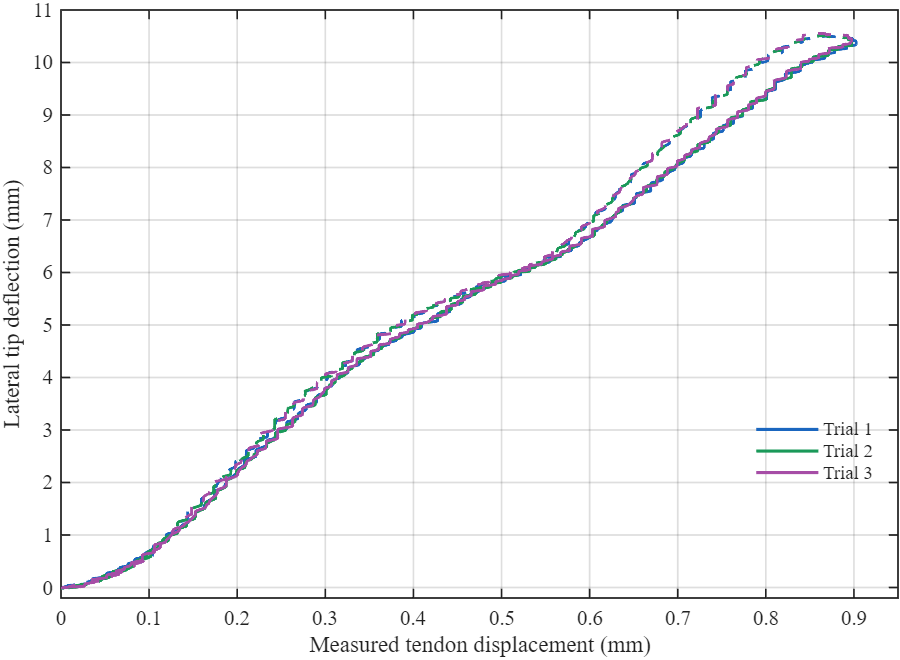}
   \caption{Experimental tendon loading--unloading hysteresis over three trials. Lateral tip deflection is plotted against measured tendon displacement. Different colors indicate individual trials, while solid and dashed lines represent loading and unloading, respectively.}
    \label{fig:C2_hysteresis}
    \vspace{-0.4cm}
\end{figure}

As shown in Fig.~\ref{fig:C2_hysteresis}, the three trials exhibited consistent loading and unloading trajectories. The unloading trajectories generally produced larger lateral tip deflections than the loading trajectories at equivalent tendon displacements.
The difference in lateral tip deflection between loading and unloading became more pronounced at larger tendon displacements, reaching a maximum of $0.75 \pm 0.02$~mm before decreasing near the maximum tendon displacement. The mean loading--unloading difference across the three trials was approximately 0.27~mm. These results demonstrate repeatable, displacement-dependent hysteresis in the guidewire bending response under the tested actuation conditions.

The influence of inner-tube insertion on the guidewire bending response was investigated at insertion depths of 0, 10, and 20~mm.
Advancing the inner tube into the notched section modifies the effective bending length and mechanical support of the guidewire.

Three experimental trials were conducted for each configuration using identical tendon displacement trajectories, reaching approximately 0.9~mm.
The lateral tip deflection was obtained from the EM tracking measurements.

\begin{figure}[t]
    \centering
    \includegraphics[width=0.8\columnwidth]
    {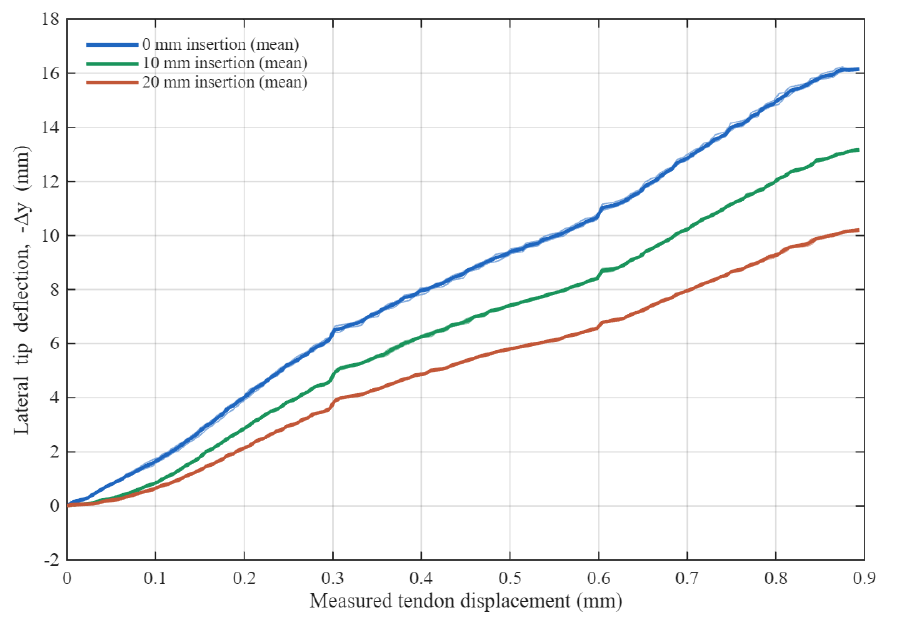}
    
    \caption{Experimental influence of inner-tube
    insertion on guidewire bending. Mean lateral
    tip deflection versus measured tendon
    displacement for insertion depths of
    0, 10, and 20~mm (three trials per condition).}
    \label{fig:inner_tube_effect}
    \vspace{-0.4cm}
\end{figure}

As shown in Fig.~\ref{fig:inner_tube_effect}, increasing the inner-tube insertion depth progressively reduced the lateral tip deflection for a given tendon displacement.
The mean peak tip deflections were $16.25 \pm 0.10$~mm, $13.20 \pm 0.10$~mm, and $10.25 \pm 0.07$~mm for insertion depths of 0, 10, and 20~mm, respectively.
Compared with the fully retracted configuration, these correspond to reductions of approximately 18.77\% and 36.94\% for the 10 and 20~mm configurations, respectively.

These results demonstrate that inner-tube insertion provides an effective means of modulating the guidewire bending response under tendon actuation, with consistent behavior across repeated trials.

\section{Conclusions}
\label{sec:conclusion}

This paper presented the design, modeling, and experimental evaluation of a portable 4-DOF robotically steerable guidewire system.
The developed compact actuation mechanism integrates guidewire linear translation, dual-motor axial rotation, tendon-driven bending, and inner-tube translation within a cylindrical assembly measuring 35~mm in diameter and 115.5~mm in length.
A forward kinematic model incorporating asymmetric notch geometry, tendon elasticity, friction, and variable effective bending length was developed to predict the guidewire tip position.

Experimental results demonstrated consistent encoder-based position tracking across all five actuators.
Comparison with electromagnetic tracking measurements yielded three-dimensional tip-position RMSEs of 0.12, 0.78, and 1.44~mm for linear translation, tendon bending, and combined actuation, respectively.
Bending experiments revealed repeatable loading--unloading hysteresis, while increasing inner-tube insertion from 0 to 20~mm reduced the peak lateral tip deflection from 16.25 to 10.25~mm.
These findings demonstrate the capability of the proposed system to provide controlled guidewire actuation and adjustable bending behavior.
The larger prediction errors observed under combined actuation indicate limitations of the current kinematic model.
Future work will focus on improving the kinematic model by accounting for nonlinear deformation and hysteresis, developing closed-loop tip-position control, and evaluating guidewire navigation in vascular phantoms.





\bibliographystyle{IEEEtran}
\bibliography{root}

\end{document}